\documentclass[10pt,twocolumn,letterpaper]{article}
\usepackage{arxiv}

\usepackage{multirow}
\usepackage{colortbl}
\usepackage{pifont}
\usepackage{xspace}
\usepackage{placeins}
\usepackage{tcolorbox}
\usepackage{fvextra}

\newcommand{\gtext}[1]{\textcolor{gray}{#1}}
\newcommand{\method}{VideoGeneralist\xspace}
\newcommand{\tskill}[1]{{\footnotesize\texttt{#1}}}

\definecolor{solverblue}{RGB}{47,79,111}
\definecolor{proposergreen}{RGB}{52,94,75}
\definecolor{skillpurple}{RGB}{93,72,112}
\newenvironment{promptpanel}[2][solverblue]{%
  \begin{tcolorbox}[colback=#1!2,colframe=#1!40,colbacktitle=#1!10,
    coltitle=black,fonttitle=\small\sffamily\bfseries,title={#2},
    fontupper=\small,boxrule=0.45pt,arc=1mm,
    left=8pt,right=8pt,top=6pt,bottom=6pt]}{\end{tcolorbox}}
\newcommand{\promptfile}[1]{%
  \VerbatimInput[fontsize=\small,breaklines=true,breakanywhere=true,
    breaksymbolleft={},breaksymbolright={},tabsize=2]{supplement/prompts/#1}}

\definecolor{cvprblue}{rgb}{0.21,0.49,0.74}
\usepackage[pagebackref,breaklinks,colorlinks,allcolors=cvprblue]{hyperref}
\usepackage{xcolor}

\title{\texorpdfstring{\method}{VideoGeneralist}: Coding Agents Are Strong Video Reasoners}

\author{
  \begin{tabular}[t]{@{}c@{}}
    Joseph Fioresi\thanks{Majority of work done as an intern at Adobe Research} \\
    University of Central Florida \\
    \texttt{joseph.fioresi@ucf.edu}
  \end{tabular}
  \qquad
  \begin{tabular}[t]{@{}c@{}}
    Fabian Caba Heilbron \\
    Adobe Research \\
    \texttt{caba@adobe.com}
  \end{tabular}
  \qquad
  \begin{tabular}[t]{@{}c@{}}
    Shwetha Ram \\
    Adobe Research \\
    \texttt{shwethar@adobe.com}
  \end{tabular}
  \\\noalign{\vskip 0.5em}
  \begin{tabular}[t]{@{}c@{}}
    Mubarak Shah \\
    University of Central Florida \\
    \texttt{mshah@ucf.edu}
  \end{tabular}
  \qquad
  \begin{tabular}[t]{@{}c@{}}
    Pankaj Nathani \\
    Adobe Research \\
    \texttt{pankajn@adobe.com}
  \end{tabular}
  \\\noalign{\vskip 0.5em}
   \url{https://joefioresi718.github.io/VideoGeneralist_webpage/}
}

\begin{document}
\maketitle

\begin{abstract}
Answering questions about long recordings or multiple related videos requires finding and relating a small fraction of their visual content. Which moments matter can depend on earlier observations, making visual inspection an iterative part of reasoning. Agentic video methods support this process, but rely on specialized tools, memory structures, and search procedures designed for the settings they target. We demonstrate that coding agents, designed for open-ended, multi-step problem solving in a terminal, are strong video reasoners without specialized design. We present \method, which adapts a minimally configured coding agent to video understanding, allowing it to compose visual reasoning procedures through a vision--language model (VLM) query interface rather than a hand-designed visual toolset. For each query, the agent selects the videos, temporal windows, and frame rate, then uses the response to decide what to inspect next. Its initial instructions describe only this interface, without prescribing reasoning strategies. Across cross-video reasoning, long-video understanding, and temporal action localization, \method matches or exceeds hand-designed agentic frameworks that use the same backbones. \method can also improve from experience: a separate proposer agent refines reusable instructions, or \emph{skills}, from execution traces and task feedback while all model parameters remain frozen. With learned skills, \method achieves 65.6\% accuracy on CrossVid, surpassing the prior best method by 2.7 percentage points. We also demonstrate cross-dataset skill transfer, with skills evolved on one dataset improving performance on other benchmarks.
\end{abstract}

\begin{figure}[t]
    \centering
    \includegraphics[width=0.95\linewidth]{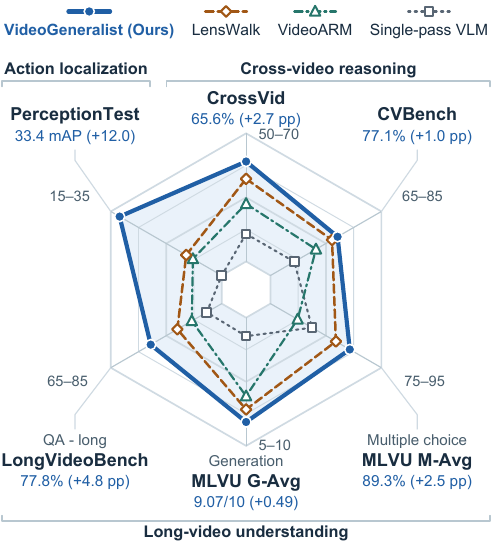}
    \vspace{-.4mm}
    \caption{\textbf{Coding agents are strong video reasoners.} \method connects a coding agent to a video VLM through a single query command. All methods use the same model backbones. Blue labels give the score of \method and its gain over LensWalk~\cite{li2026lenswalk} (pp: percentage points); axis ranges differ. Without hand-designed video tools, \method achieves the best performance across a variety of tasks and benchmark metrics.}
    \vspace{-2mm}
    \label{fig:teaser}
\end{figure}

\section{Introduction}
\label{sec:intro}

When following a cooking tutorial, people rarely watch it from the beginning to find a step they missed. They scrub through the timeline, stop near the right moment, and replay a few seconds to see exactly how the dumplings are folded. Each glance determines where to look next. Questions about long or multiple videos call for the same search: whether two cooks, each filmed in a separate video, both add salt depends on a few seconds in each recording. A vision--language model (VLM) answering in a single pass cannot search this way: it must fix its frame sampling before knowing where the evidence lies, so brief events can be missed in long recordings and across related videos~\cite{wang2024videoagent, li2026lenswalk}.

Language-model-based methods address this limitation by separating reasoning from perception. Early approaches answer from captions of short clips~\cite{zhang-etal-2024-simple} or decompose questions into programs or modular stages that call visual models~\cite{choudhury2023zero, min2024morevqa}. Agentic methods further let the model gather evidence over multiple steps: they iteratively query VLM tools~\cite{wang2024videoagent}, search videos with grounding and retrieval tools~\cite{yuan2025thinkvideosagenticlongvideo, zhang2026deep, lin2026videoseek}, adjust temporal scope and sampling density of observations~\cite{li2026lenswalk, wang2026active}, maintain hierarchical or long-term memories~\cite{yin2026videoarm, long2026seeing}, or coordinate multiple agents through feedback~\cite{zhou2026reagent}. In these systems, much of how evidence is gathered is designed by hand: which tools exist, what memory retains, and how reasoning and perception interact. These choices are tailored to the setting each method targets. This raises a more fundamental question: \emph{how much of this video-specific machinery is necessary, and how much can a general-purpose agent accomplish on its own?}

Recent methods reduce this manual design in two ways. Some update model parameters, training video agents with reinforcement learning~\cite{yang2026longvt, zhang2026eva}, including for cross-video reasoning~\cite{qiu2026agentcvr}. Others extend a video-specific toolset with learned tools~\cite{huang2026meta,ye2026videoresearcher}. Both approaches still treat video reasoning as a problem requiring specialized capabilities, whether trained into the model or built into its tools.

Modern coding agents~\cite{openai_codex_cli, anthropic_claude_code, github_copilot_cli} offer an alternative that requires neither parameter updates nor a video-specific toolset. Working in a terminal, these general-purpose agents solve complex multi-step problems: they decompose tasks, record intermediate results in files, and check their work before answering. Video questions call for similar behavior, such as locating candidate moments, narrowing them, and reconciling conflicting observations. This suggests that general problem-solving capabilities could support video reasoning without prescribed video-specific procedures.

\begin{figure*}[t]
    \centering
    \includegraphics[width=\linewidth]{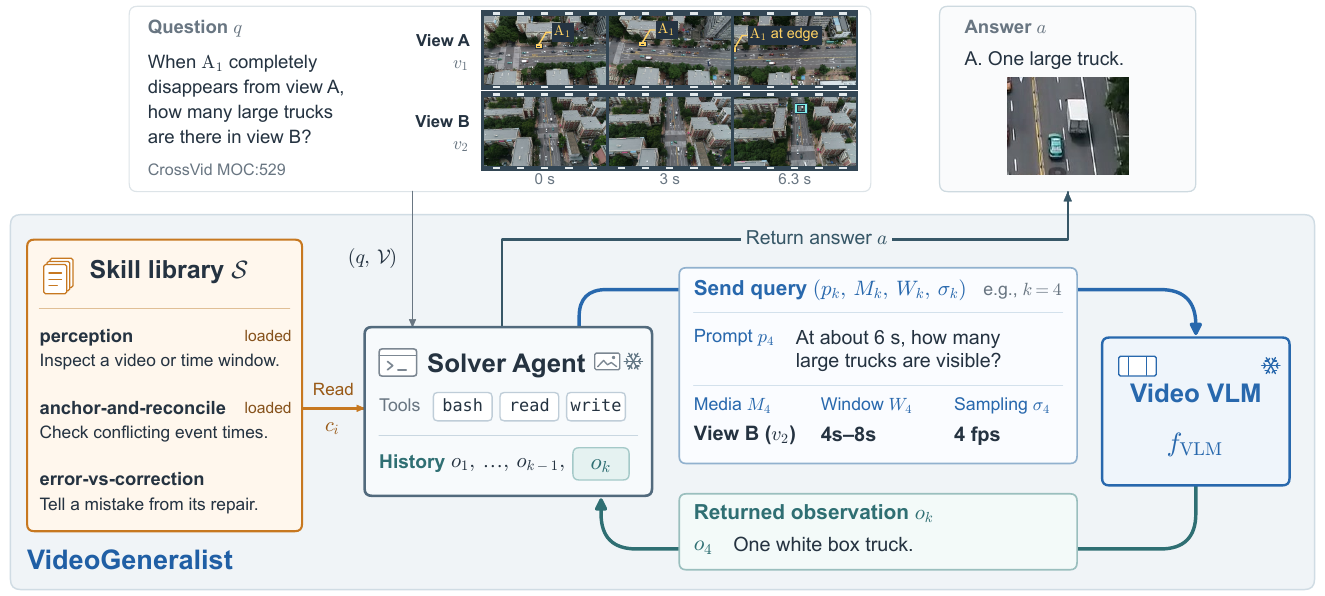}
    \vspace{-4mm}
    \caption{\textbf{Video question answering with \method.} Given a question $q$ and videos $\mathcal{V}$, the solver coding agent reads relevant skills from library $\mathcal{S}$ and selects the prompt, input media, time window, and sampling settings for each video VLM query. In the CrossVid~\cite{li2026crossvid} example, the fourth query samples view~B from 4 to 8\,s at 4\,fps to count large trucks near the time $A_1$ leaves view~A. Each query returns a text observation $o_k$. The solver uses the accumulated observations to decide what to inspect next or whether to return its answer $a$.}
    \label{fig:overview}
\end{figure*}

We present \method, a framework in which a coding agent serves as the \emph{solver}, composing its own video analyses (\cref{fig:overview}). The solver runs in Pi~\cite{zechner_pi}, a coding-agent \emph{harness}, which comprises the execution environment, tools, and instructions surrounding a model~\cite{lee2026metaharnessendtoendoptimizationmodel}. Its tools provide file access, search, and shell commands. Using these tools alone, the solver already outperforms single-pass VLM inference on every benchmark we evaluate (\cref{fig:ablation}). To give it flexible access to visual evidence, we add a single command for querying a VLM: the solver specifies one or more videos, each with an optional temporal window, a frame rate, and a question, then receives a textual answer back from the VLM. With this command, the solver can skim a recording at a low frame rate, re-examine a few seconds densely, or ask a question that compares several videos. Beyond instructions for calling this command, we provide no video-specific tools or reasoning strategies.

Without specialized guidance, the solver works out its approach to each question independently. Useful strategies, such as localizing a brief event or resolving conflicting observations, can nonetheless recur across questions. To let the solver learn from experience, we capture these strategies from its executions as reusable \emph{skills}: instruction files, optionally accompanied by scripts, that the solver can load when relevant. Following prior harness- and skill-evolution methods~\cite{lee2026metaharnessendtoendoptimizationmodel, alzubi2026evoskill, tang2026wikiskill}, a separate \emph{proposer agent} reviews the solver's execution traces and task feedback to refine the skill library through \emph{skill evolution}. For example, one evolved skill notes an observation that the VLM tends to agree with leading questions, and directs the solver to ask open ones instead, such as ``Describe what the person does'' rather than ``Does the person take a picture?'' (\cref{sec:supp-skills}).

We evaluate cross-video reasoning on CrossVid~\cite{li2026crossvid} and CVBench~\cite{zhu2025cvbench}, long-video understanding on MLVU~\cite{zhou2025mlvu} and LongVideoBench~\cite{wu2024longvideobench}, and temporal action localization on PerceptionTest~\cite{patraucean2023perception}. With matched backbones and before skill evolution, \method matches or exceeds VideoARM~\cite{yin2026videoarm} and LensWalk~\cite{li2026lenswalk} on every benchmark. The largest margin is on PerceptionTest (+6.8~mAP), whose short videos require localizing dense fine-grained boundaries, unlike the long-video setting these frameworks were designed for. Learned skills further improve every benchmark; on CrossVid, \method surpasses the prior best by 2.7\% (\cref{fig:teaser}). We also demonstrate cross-dataset skill transfer: CrossVid- and MLVU-evolved skills improve CVBench and LongVideoBench accuracy.

\noindent In summary, our contributions are:
\begin{itemize}
    \item \textbf{A coding-agent framework for video reasoning.} We present \method (\cref{sec:method}), which adapts a minimally configured coding agent to video understanding through a single VLM query interface, without hand-designed video tools or prescribed reasoning strategies.
    \item \textbf{Coding agents rival hand-designed video agents.} With matched backbones, \method matches or exceeds hand-designed agentic frameworks across cross-video reasoning, long-video understanding, and temporal action localization (\cref{sec:main-results,tab:main}). Even before skill evolution, it raises action-localization mAP on PerceptionTest from 21.4 (LensWalk) to 28.2.
    \item \textbf{Video reasoning skills learned from experience.} We show that evolved skills further improve each benchmark and transfer across datasets, with all model parameters fixed (\cref{sec:learning-results,sec:analysis}). With learned skills, \method reaches 65.6\% accuracy on CrossVid, 2.7 points above the prior state of the art.
\end{itemize}

\section{Related work}
\label{sec:rel_works}

\noindent\textbf{Video understanding with agents.}
Video VLMs typically answer in a single pass over sampled frames~\cite{bai2025qwen3, zhang2025videollama}, which becomes limiting for long recordings~\cite{zhou2025mlvu, wu2024longvideobench, xiao2024can, patraucean2023perception} and questions spanning multiple videos~\cite{zhu2025cvbench, li2026crossvid}. Modular methods reason over clip captions, retrieved videos, or programs that compose visual modules~\cite{zhang-etal-2024-simple, jeong2025videorag, gupta2023visprog, suris2023vipergpt, choudhury2023zero, min2024morevqa}. Agentic methods instead gather evidence over multiple steps, using dedicated search and grounding tools~\cite{wang2024videoagent, yuan2025thinkvideosagenticlongvideo, lin2026videoseek, zhang2026deep, wang2026active}, structured memories~\cite{yin2026videoarm, long2026seeing}, or multiple coordinating agents~\cite{zhou2026reagent}, and some train these behaviors into the model~\cite{yang2026longvt, zhang2026eva, qiu2026agentcvr}. LensWalk~\cite{li2026lenswalk} lets a reasoning model plan each observation in a reason--plan--observe loop, selecting the time span and sampling density for a VLM observer. Instead, our \method surrounds its VLM interface with only the general tools of a coding agent, specifying no video-specific tools, memory structures, or search procedures, and keeps all model parameters fixed.

\noindent\textbf{Coding agents.}
Coding agents apply the reason-and-act loop of LLM agents~\cite{yao2023react} to software tasks, working through a terminal and file system with a small set of general tools~\cite{yang2024sweagent, wang2025openhands, openai_codex_cli, anthropic_claude_code, github_copilot_cli, zechner_pi}, and also serve as components of generalist multi-agent systems~\cite{fourney2024magentic}. We apply such an agent to video understanding, adding only a VLM query command and instructions for its use.

\noindent\textbf{Learning from experience without parameter updates.}
Execution feedback can improve the components surrounding a fixed model, including prompts and demonstrations~\cite{khattab2023dspy, opsahl2024optimizing, agrawal2026gepa}, agent workflows~\cite{hu2025automated, zhang2025aflow}, harness code~\cite{lee2026metaharnessendtoendoptimizationmodel}, and libraries of reusable skills~\cite{wang2024voyager, alzubi2026evoskill, tang2026wikiskill, yan2026skillevo, zhang2026memskill}. For video understanding, META abstracts successful tool trajectories into macro-tools~\cite{huang2026meta}, and concurrent work designs new observation tools from execution feedback~\cite{ye2026videoresearcher}. In contrast, we follow skill-evolution methods~\cite{alzubi2026evoskill, tang2026wikiskill} to learn reusable instructions, optionally with supporting scripts, that guide how the solver gathers and reasons over visual evidence through a fixed VLM query interface.

\section{Method}
\label{sec:method}

\method adapts a coding agent to video understanding by giving it a single command for querying a VLM (\cref{fig:overview}). The coding agent acts as the \emph{solver}: it decides what to inspect, queries the VLM, and uses the answers to guide its analysis. We first define the task (\cref{sec:setup}), then describe the solver (\cref{sec:coding-agent}) and its VLM query interface (\cref{sec:framework}). Finally, we describe how the solver's skills are refined from execution experience (\cref{sec:evolution}). All model parameters remain fixed throughout.

\subsection{Problem setup}
\label{sec:setup}

Given a question $q$ and a set of $m$ videos $\mathcal{V}=\{v_1,\dots,v_m\}$, the goal is to produce an answer $a$ in the format required by the task, such as a multiple-choice option, free-form text, or one or more temporal intervals. The evidence needed for $a$ may be brief and may occur at different times within a video or across several videos. We therefore treat answering as an interactive process: the solver chooses what to inspect, uses the resulting observations to guide further analysis, and combines the evidence into an answer.

\subsection{Solver agent}
\label{sec:coding-agent}

The solver pairs an LLM or VLM backbone with the open-source Pi coding-agent harness~\cite{zechner_pi}. Pi provides general-purpose tools for reading and editing files (\texttt{read}, \texttt{write}, \texttt{edit}), executing shell commands (\texttt{bash}), and searching files (\texttt{grep}, \texttt{find}, \texttt{ls}). At each step, the model either requests tool calls or returns an answer; the harness executes the requested calls and appends their outputs to the interaction history before querying the model again. Each question runs in an isolated sandbox with its own workspace, preventing access to reference answers and other evaluation data. Files in the workspace persist across steps, so the solver can store intermediate observations and write supporting code as needed. Pi supports multiple model providers, allowing us to change the backbone while retaining the same agent loop and tools. With only these tools, the solver can extract frames with code and, when its backbone accepts images, inspect them using its native vision. However, it lacks direct access to video as a temporal sequence, which motivates a more flexible interface for observing video (\cref{sec:framework}). We evaluate this configuration, without VLM queries, as the \emph{base solver} (\cref{fig:ablation}).

\noindent\textbf{Skills.} We provide reusable instructions to the solver as \emph{skills}. A skill $s=(d,c)$ consists of a short description $d$ stating its purpose and when it applies, and content $c$ containing its instructions and optional supporting scripts. Given a skill library $\mathcal{S}=\{s_1,\dots,s_K\}$, the solver sees only the descriptions $d_1,\dots,d_K$ at the start of each question. It loads the content $c_i$ of a relevant skill into its context with \texttt{read} and can execute supporting scripts with \texttt{bash}.

\subsection{Querying a VLM}
\label{sec:framework}

\method adds a single shell command through which the solver queries a fixed video-native VLM, denoted $f_{\mathrm{VLM}}$. For its $k$-th query, the solver specifies a prompt $p_k$, input media $M_k$, temporal windows $W_k$, and sampling settings $\sigma_k$, and receives a textual answer:
\begin{equation}
    o_k = f_{\mathrm{VLM}}(p_k, M_k, W_k, \sigma_k).
    \label{eq:vlm-query}
\end{equation}
Here, $M_k$ is an ordered list of videos from $\mathcal{V}$, or images derived from them, so a single query can address one source or compare several. $W_k$ assigns each video in $M_k$ an optional window $[\tau^{\mathrm{s}},\tau^{\mathrm{e}}]$ in seconds; a video without a window is used in full. The settings $\sigma_k$ specify the frame rate, frame resolution, and sampling temperature. The sequence of queries is not fixed in advance: each query is chosen during execution based on $q$ and the preceding answers $o_1,\dots,o_{k-1}$. The interaction ends when the solver returns $a$ or reaches its execution budget. Because answers are textual, solvers without visual input can also use the interface. The VLM is configured separately from the solver, so the two backbones can be varied independently. The interface does not reveal the VLM's identity to the solver.

\noindent\textbf{Initial skill library.} We describe the command to the solver through a single skill, giving the initial library $\mathcal{S}_0=\{s_{\mathrm{VLM}}\}$. Its content lists the command's arguments with brief usage examples; we provide this skill and all other prompts in \cref{sec:imp_details}. It prescribes no video-reasoning strategies; the solver relies on its pretrained capabilities to decide how to approach each question.

\subsection{Learning from experience}
\label{sec:evolution}

\begin{figure}
    \centering
    \includegraphics[width=0.9\linewidth]{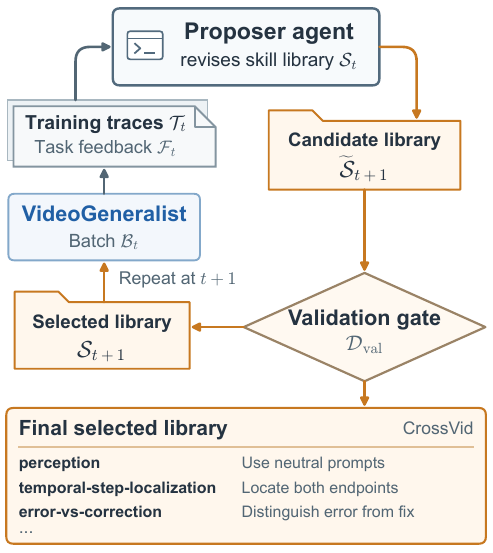}
    \caption{\textbf{Learning from experience.} At generation $t$, the solver uses library $\mathcal{S}_t$ to answer a training batch $\mathcal{B}_t$. The proposer uses the resulting traces $\mathcal{T}_t$, task feedback $\mathcal{F}_t$, and revision history $\mathcal{H}_t$ to produce a candidate library $\widetilde{\mathcal{S}}_{t+1}$. The validation gate evaluates the candidate on $\mathcal{D}_{\mathrm{val}}$ and selects the library $\mathcal{S}_{t+1}$ for the next batch. The bottom panel shows three of the eight skills in the best retained CrossVid library used in \Cref{tab:skill-usage}.}
    \vspace{-2mm}
    \label{fig:skill-evolution-loop}
\end{figure}

Because $\mathcal{S}_0$ prescribes no strategies and each question begins with a fresh context, strategies that succeed on one question are unavailable for the next. Following prior methods~\cite{alzubi2026evoskill, tang2026wikiskill}, we refine the skill library over successive generations, indexed by $t$, through a process referred to as \emph{skill evolution} (\cref{fig:skill-evolution-loop}). Dataset development questions are divided into a training set $\mathcal{D}_{\mathrm{train}}$ and a validation set $\mathcal{D}_{\mathrm{val}}$ (\cref{sec:exp-setup}). At generation $t$, the solver answers a batch $\mathcal{B}_t \subset \mathcal{D}_{\mathrm{train}}$ using the current library $\mathcal{S}_t$. We record its execution traces $\mathcal{T}_t$, including tool calls, VLM queries and answers, skill usage, and final answers. The feedback $\mathcal{F}_t$ contains reference answers and task scores for $\mathcal{B}_t$, together with the validation scores of previous libraries.

\noindent\textbf{Proposer agent.} Following Meta-Harness~\cite{lee2026metaharnessendtoendoptimizationmodel}, the proposer is a separate coding agent that can inspect traces $\mathcal{T}_t$ and training feedback $\mathcal{F}_t$ and modify the library's instructions and scripts. We instruct it to identify successful strategies and recurring failure modes across training questions and to revise the library accordingly. To encourage generalization, each skill should state when and how a strategy applies, without relying on particular answers or benchmark-specific rules. The proposer also states the expected effect of each update on the solver's behavior, which later generations test. Across generations, it retains previous library snapshots, their validation scores, and a persistent notebook; we denote this history by $\mathcal{H}_t$. These records are available only to the proposer; the solver receives only the skill library. From these inputs, the proposer revises the skill library as a whole, creating, editing, merging, or removing skills to produce a candidate library:
\begin{equation}
    \widetilde{\mathcal{S}}_{t+1}
    = \operatorname{Propose}(\mathcal{S}_t,\mathcal{T}_t,\mathcal{F}_t,\mathcal{H}_t).
    \label{eq:skill-revision}
\end{equation}
Evolved skills may include executable scripts that the solver runs through its existing \texttt{bash} tool; they are not exposed as new tools. The solver's tools, the VLM interface, and all model parameters remain unchanged. Proposer prompts may be found in \cref{sec:supp-proposer}.

\noindent\textbf{Validation and selection.} We use validation-gated updates, evaluating each candidate library $\widetilde{\mathcal{S}}_{t+1}$ on $\mathcal{D}_{\mathrm{val}}$ to determine the library $\mathcal{S}_{t+1}$ used in the next generation. We retain the best-performing library, allowing a limited patience window for further revision before reverting to it. Following prior skill-evolution methods~\cite{alzubi2026evoskill, tang2026wikiskill}, the proposer receives validation score summaries to inform subsequent revisions. It receives no validation questions, reference answers, or execution traces; detailed error analysis uses the training data. After evolution, the best retained library remains fixed throughout test evaluation, and test questions are answered by the solver and VLM without the proposer.

\begin{table*}[t]
\centering
\setlength{\tabcolsep}{6pt}
\renewcommand{\arraystretch}{1.03}
\caption{\textbf{Comparison with hand-designed video agents.} All agentic methods use Opus 4.8 as the reasoning model and Gemini 3.6 Flash as the VLM; the single-pass baseline applies Gemini 3.6 Flash directly using native frame sampling. \gtext{Gray}: \method without evolved skills, using only the VLM interface skill $\mathcal{S}_0$. MLVU G-Avg is on a 0--10 scale. $^{\dagger}$CrossVid-evolved skills. $^{\ddagger}$MLVU-evolved skills. \textbf{Bold}: best. Even without evolved skills, \method matches or exceeds both hand-designed frameworks on every benchmark.}
\label{tab:main}
\begin{tabular}{l cc ccc c}
\toprule[1.2pt]
\multirow{3}{*}{\textbf{Method}} & \multicolumn{2}{c}{\textbf{Cross-video}} & \multicolumn{3}{c}{\textbf{Long-video}} & \textbf{Localization} \\
\cmidrule(lr){2-3}\cmidrule(lr){4-6}\cmidrule(lr){7-7}
 & CrossVid & CVBench & \multicolumn{2}{c}{MLVU} & LongVideoBench & PerceptionTest \\
\cmidrule(lr){4-5}
 & \footnotesize Acc.\ \% & \footnotesize Acc.\ \% & \footnotesize M-Avg \% & \footnotesize G-Avg & \footnotesize Acc.\ \% & \footnotesize mAP \\
\midrule
Single-pass VLM & 54.3 & 69.3 & 82.5 & 5.72 & 67.7 & 15.0 \\
VideoARM~\cite{yin2026videoarm} & 59.0 & 73.2 & 79.9 & 8.06 & 70.4 & 20.2 \\
LensWalk~\cite{li2026lenswalk} & 62.9 & 76.1 & 86.8 & 8.58 & 73.0 & 21.4 \\
\midrule
\rowcolor{cvprblue!8}
\method (ours) & \textbf{65.6} & \textbf{77.1}$^{\dagger}$ & \textbf{89.3} & \textbf{9.07} & \textbf{77.8}$^{\ddagger}$ & \textbf{33.4} \\
\rowcolor{cvprblue!8}
\quad \gtext{w/o evolved skills} & \gtext{63.3} & \gtext{76.4} & \gtext{87.3} & \gtext{8.59} & \gtext{75.9} & \gtext{28.2} \\
\bottomrule[1.2pt]
\end{tabular}
\vspace{-1.5mm}
\end{table*}

\section{Experiments}
\label{sec:experiments}

We evaluate \method on cross-video reasoning, long-video understanding, and temporal action localization. We first compare it with hand-designed video agents using the same backbones (\cref{sec:main-results}), then examine the effect of learning from experience (\cref{sec:learning-results}). Finally, we analyze the framework components, model backbones, and how \method scales across model generations (\cref{sec:analysis}).

\subsection{Experimental setup}
\label{sec:exp-setup}

\noindent\textbf{Benchmarks and metrics.} CrossVid~\cite{li2026crossvid} and CVBench~\cite{zhu2025cvbench} require comparing and relating observations across multiple videos. We evaluate all 10 CrossVid tasks and all 15 CVBench tasks, reporting question-weighted accuracy under each task's correctness rule. For long-video understanding, we use the MLVU dev set~\cite{zhou2025mlvu} and report M-Avg, the mean accuracy over its seven multiple-choice tasks, and G-Avg, the mean score over its two generation tasks, on a 0--10 scale. On LongVideoBench~\cite{wu2024longvideobench}, we report multiple-choice accuracy on the \emph{long} subset of the official validation set, following LensWalk~\cite{li2026lenswalk}. For PerceptionTest~\cite{patraucean2023perception}, we evaluate temporal action localization and report mAP averaged over action classes and temporal IoU thresholds $\{0.1,0.2,0.3,0.4,0.5\}$.

\noindent\textbf{Data partitions.} Because skill evolution (\cref{sec:evolution}) uses benchmark data, we split CrossVid and MLVU into 20\% development data and 80\% testing data for each benchmark, following \cite{hu2025automated,zhang2025aflow}. For PerceptionTest, development uses the official training set and testing uses the official labeled validation set. Development data are further divided into the training set $\mathcal{D}_{\mathrm{train}}$ and validation set $\mathcal{D}_{\mathrm{val}}$ (\cref{sec:evolution}). CVBench and LongVideoBench are used only to evaluate transfer, so we evaluate on all of CVBench and on the full LongVideoBench subset described above. Exact partition sizes are given in \cref{sec:supp-data-splits}.

\noindent\textbf{Configurations.} Unless mentioned otherwise, we report \method with its evolved library. To isolate the effect of skill evolution, we also evaluate \method without evolved skills, which uses only the VLM interface skill $\mathcal{S}_0$ (\cref{sec:framework}). For analysis, we also evaluate the \emph{base solver}, which uses only Pi's general-purpose tools and the backbone's native visual processing, without VLM queries or skills (\cref{sec:coding-agent}). All compared configurations use the same solver and VLM backbones and reasoning settings. No method is provided with web access.

\noindent\textbf{Baselines.} The \emph{single-pass} baseline answers each question directly from provider-native sampling of the supplied videos using the same VLM as \method. We compare with two hand-designed agentic frameworks, VideoARM~\cite{yin2026videoarm} and LensWalk~\cite{li2026lenswalk}, using the same reasoning model and VLM. Both were designed for single videos, so we adapt them to multiple-video inputs. All methods share input preparation and scoring, while each framework retains its own procedure for visual inspection.

\noindent\textbf{Models.} Unless otherwise noted, the solver uses Claude Opus 4.8~\cite{anthropic2026opus48} with \texttt{xhigh} reasoning effort, and the VLM is Gemini 3.6 Flash~\cite{google2026gemini36flash} with \texttt{low} reasoning effort. The proposer also uses Claude Opus 4.8. For the backbone analysis, we also evaluate the open-source Qwen3.6-27B~\cite{qwen2026qwen36}. Every method has a 20-minute limit per question. Invalid, empty, or timed-out answers receive no credit.

\noindent\textbf{Skill evolution.} We evolve libraries on CrossVid, MLVU, and PerceptionTest, starting from $\mathcal{S}_0$. Each run lasts 10 generations with a patience of 2, and each training batch $\mathcal{B}_t$ of 64 questions is used for two consecutive generations. After every generation, we evaluate the candidate library on $\mathcal{D}_{\mathrm{val}}$, capped at 500 questions, using accuracy for CrossVid and MLVU and action-localization mAP for PerceptionTest. To test transfer, we apply the CrossVid-evolved library to CVBench and the MLVU-evolved library to LongVideoBench without further evolution or selection.

\subsection{Comparison with hand-designed frameworks}
\label{sec:main-results}

\Cref{tab:main} compares \method with hand-designed agentic frameworks that use the same reasoning model and VLM. \method achieves the best result on every metric, reaching 65.6\% accuracy on CrossVid, 2.7 points above LensWalk. Even without evolved skills, \method matches or exceeds VideoARM and LensWalk on every benchmark; we analyze the contribution of evolved skills in \cref{sec:learning-results}. On PerceptionTest, \method without evolved skills raises mAP from 21.4 to 28.2. VideoARM and LensWalk were designed for long-video question answering, and their tools are built to localize moments within long videos. However, localization on PerceptionTest instead requires precise boundaries for many brief actions within short videos. \method naturally adapts the videos, temporal windows, and frame rates of each query to handle the task at hand. These results demonstrate that a coding agent given a single VLM query command can rival hand-designed video agents without video-specific tools or prescribed reasoning strategies.

\subsection{Learning from experience}
\label{sec:learning-results}

\begin{figure}[t]
\centering
\includegraphics[width=\linewidth]{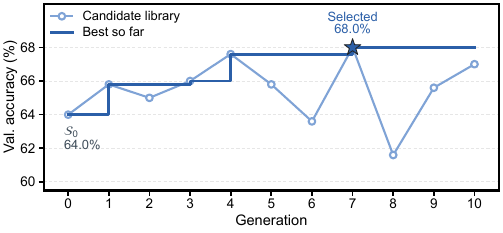}
\vspace{-4mm}
\caption{\textbf{Validation accuracy during skill evolution on CrossVid.} Each point is a candidate library proposed in one generation; the step line tracks the best library so far. Candidates vary considerably, so validation-gated selection retains only improvements, raising validation accuracy from 64.0\% with $\mathcal{S}_0$ to 68.0\%.}
\vspace{-1.2mm}
\label{fig:evolution}
\end{figure}

Evolved skills improve every benchmark on which they are evolved (\cref{tab:main}), raising MLVU M-Avg from 87.3\% to 89.3\% and PerceptionTest action-localization mAP from 28.2 to 33.4. \Cref{fig:evolution} shows validation accuracy during skill evolution on CrossVid. Candidate libraries vary considerably between generations, so validation-gated selection (\cref{fig:skill-evolution-loop}) retains only improved libraries, raising validation accuracy from 64.0\% to 68.0\%. This gain correlates well with the held-out test split, where the selected library raises accuracy by 2.3\%.

\noindent\textbf{Skill usage.} \Cref{tab:skill-usage} attributes the CrossVid gain from evolved skills to the questions on which each skill is loaded. The solver loads the VLM skill on nearly every question, but chooses to load each strategy skill more selectively. For example, \texttt{error-vs-correction} is loaded on 9.1\% of questions, typically for the procedural error analysis task. Skills are usually loaded upfront, before the solver begins its analysis, in 98.5\% of the questions on which one is loaded; occasionally, the solver loads an additional skill later, typically when its observations remain inconclusive. Every evolved skill yields a net gain where it is loaded.

\begin{table}[t]
\centering
\small
\setlength{\tabcolsep}{1.5pt}
\caption{\textbf{Effect of evolved skills on CrossVid.} For each skill in the evolved library, the percentage of test questions on which the solver loads it (\emph{Loaded}) and the net change in overall test accuracy on those questions (\emph{Net}). Rows overlap, since multiple skills may be loaded. Every evolved skill yields a net gain where it is loaded.}
\vspace{-1mm}
\label{tab:skill-usage}
\begin{tabular}{l c c}
\toprule
Skill & Loaded (\%) & Net (pp) \\
\midrule
\tskill{perception} (VLM) & 97.8 & +2.24 \\
\midrule
\tskill{error-vs-correction} & 9.1 & +0.70 \\
\tskill{multi-video-criterion-tally} & 17.0 & +0.59 \\
\tskill{order-steps-by-dependency} & 6.5 & +0.39 \\
\tskill{ground-claims-in-what-is-shown} & 5.7 & +0.27 \\
\tskill{survey-all-candidates} & 6.5 & +0.14 \\
\tskill{temporal-step-localization} & 25.9 & +0.11 \\
\tskill{anchor-and-reconcile} & 12.1 & +0.10 \\
\midrule
All questions & -- & +2.31 \\
\bottomrule
\end{tabular}
\vspace{-2mm}
\end{table}

\noindent\textbf{Skill transfer.} We test whether evolved skills remain useful beyond the benchmark they were evolved on. We apply each library unchanged, without further skill evolution or selection on the target benchmark. The CrossVid-evolved library raises CVBench accuracy from 76.4\% to 77.1\%, and the MLVU-evolved library raises LongVideoBench accuracy from 75.9\% to 77.8\% (\cref{tab:main}). Together with their transfer across model generations (\cref{fig:release-progress}), these results demonstrate that evolved skills capture strategies that generalize beyond the data and backbones used to evolve them.

\subsection{Analysis}
\label{sec:analysis}

\begin{figure}[t]
\centering
\includegraphics[width=\linewidth]{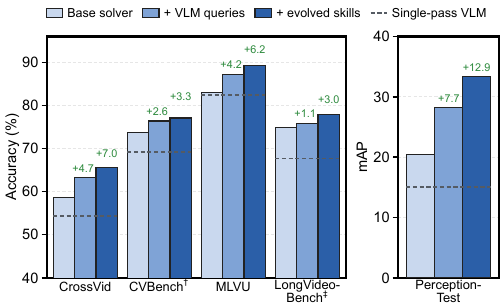}
\caption{\textbf{Component ablation.} Components of \method added one at a time, with Claude Opus 4.8 as the solver and Gemini 3.6 Flash as the VLM. Green labels give gains over the base solver; dashed lines mark single-pass. $^{\dagger}$CrossVid-evolved. $^{\ddagger}$MLVU-evolved. Each component improves every benchmark.}
\vspace{-2mm}
\label{fig:ablation}
\end{figure}

\noindent\textbf{Component ablation.} \Cref{fig:ablation} adds the components of \method one at a time. Using only its general-purpose tools, the base solver already outperforms single-pass inference on every benchmark, indicating that the coding agent's problem-solving abilities transfer to video. Adding the VLM query command improves every benchmark, most on PerceptionTest (+7.7 mAP) and CrossVid (+4.7 points), while reducing the mean runtime per CrossVid question by 65\%, from 259.2\,s to 91.0\,s. Evolved skills further improve every benchmark, with a mean runtime of 108.8\,s per CrossVid question.

\begin{figure}[t]
\centering
\includegraphics[width=\linewidth]{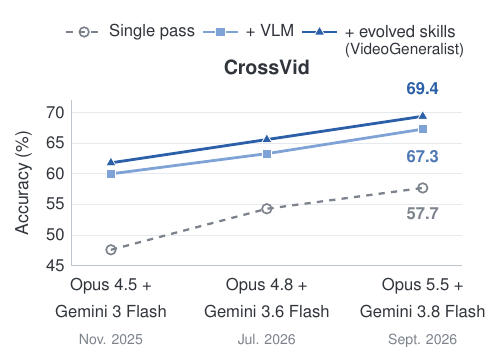}
\caption{\textbf{Scaling with model generations.} CrossVid accuracy for solver and VLM pairings released between November 2025 and September 2026. \emph{+ VLM} denotes \method without evolved skills; \emph{+ evolved skills} uses a single library evolved with Opus 4.8 and Gemini 3.6 Flash, reused unchanged across generations. \method improves with each model generation and remains above single-pass inference with the same VLM.}
\label{fig:release-progress}
\vspace{-2mm}
\end{figure}

\begin{figure}[t]
\centering
\includegraphics[width=\linewidth]{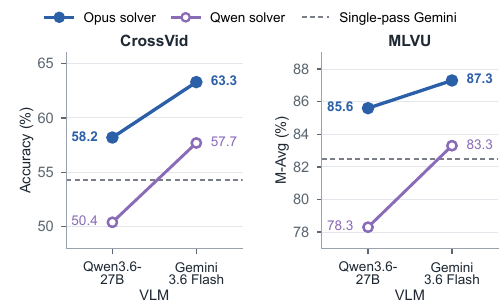}
\caption{\textbf{Solver and VLM backbones.} \method before skill evolution, swapping the solver and VLM backbones. The dashed line marks single-pass Gemini 3.6 Flash. With a strong solver, \method outperforms single-pass Gemini even when using the weaker Qwen VLM.}
\label{fig:backbones}
\vspace{-2.5mm}
\end{figure}

\begin{figure*}[!t]
\centering
\includegraphics[width=0.95\linewidth]{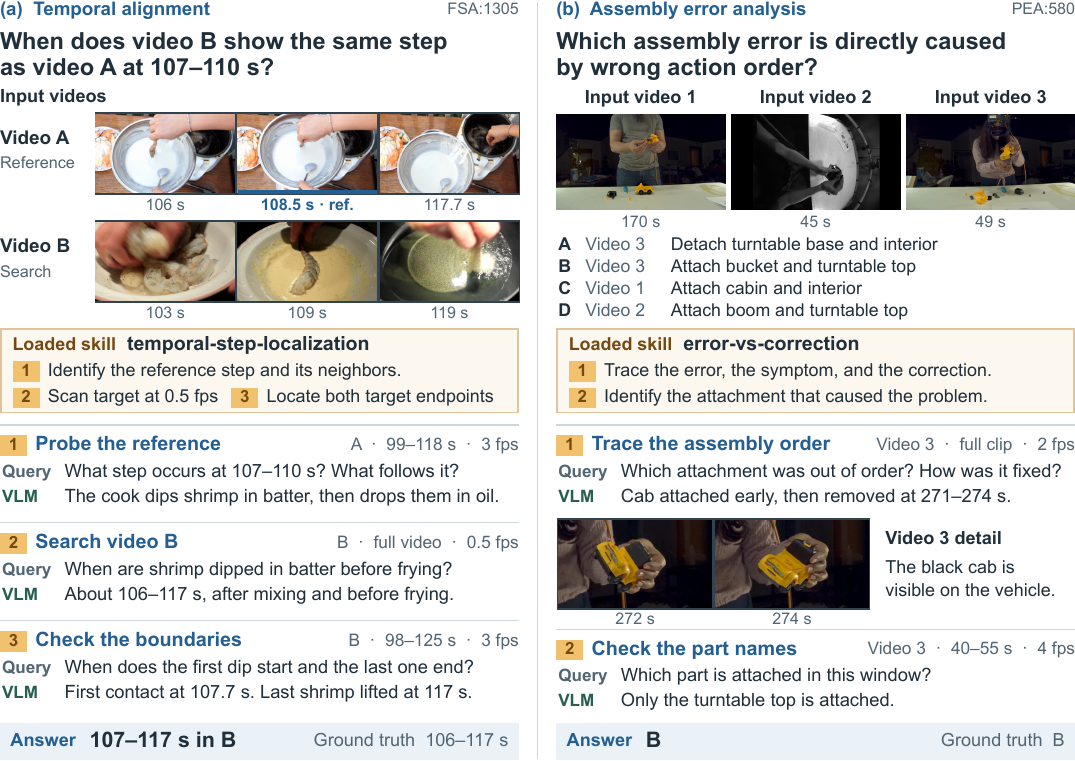}
\caption{\textbf{Skills and observations guide video queries on CrossVid.} Each run loads a task-specific skill whose steps (gold numbers) structure its queries. \textbf{(a)} The VLM describes the reference step in video~A as dipping shrimp in batter. The solver searches video~B for this action with a 0.5\,fps scan, then refines its boundaries with a 3\,fps query to 107--117\,s (ground truth 106--117\,s). \textbf{(b)} The solver traces the assembly error and its correction, then identifies the turntable top with a follow-up query on 40--55\,s. Times are relative to each clip; text is condensed from the recorded runs.}
\label{fig:qualitative}
\vspace{-2mm}
\end{figure*}

\noindent\textbf{Scaling with model generations.} Because \method adds no video-specific components beyond its VLM query interface, it can adopt newer models by changing only its backbones. \Cref{fig:release-progress} evaluates three generations of solver and VLM pairings on CrossVid, released over the past year. The accuracy of \method rises by 3.8 points with each generation, from 61.8\% to 65.6\% and then 69.4\%, and its advantage over single-pass inference with the same VLM persists throughout. We evolve the skill library once with Opus 4.8 and Gemini 3.6 Flash, then reuse it unchanged across all generations. These skills add 1.8--2.3 points in every generation, demonstrating that they transfer across backbones. Notably, these gains do not diminish with the recent frontier models released near the end of this work, suggesting that \method does not merely compensate for weaker models but rather improves as they advance.

\noindent\textbf{How the solver inspects videos.} On CrossVid, \method issues $\approx$5 VLM queries per question, often narrowing them to short temporal windows (median 24\,s) sampled at higher frame rates (median 3\,fps). Although CrossVid questions cover several videos, only 1.3\% of queries include more than one video, suggesting that the solver examines each video separately and compares them in its own reasoning. The solver also writes code to process videos itself. On PerceptionTest, where actions are brief and densely packed, \method does so in 29\% of questions, for example overlaying timestamps on extracted frames before passing them back to the VLM. No such operation is described in its instructions; the solver introduces them when a task calls for them. Further details are provided in \cref{sec:imp_details}.

\noindent\textbf{Solver and VLM backbones.} \Cref{fig:backbones} varies the solver and VLM independently, before skill evolution. Upgrading either backbone improves accuracy in every pairing. Starting from Qwen3.6-27B in both roles, a stronger VLM adds 7.3 points on CrossVid and 5.0 on MLVU, and a stronger solver adds 7.8 and 7.3 points, respectively. The strongest pairing achieves the best results, indicating that the two roles are complementary: the VLM determines what can be perceived, while the solver determines which observations to request and how to combine them. A strong solver can also partially offset a weaker VLM: Opus 4.8 using Qwen3.6-27B as its VLM outperforms single-pass Gemini 3.6 Flash on both benchmarks.

\noindent\textbf{Qualitative examples.} In \cref{fig:qualitative}, skills specify how to analyze a question, while VLM observations determine what to look for. In (a), \texttt{temporal-step-localization} provides a general procedure, which the solver follows, identifying the action as dipping shrimp in batter, reducing cross-video alignment to a targeted search for this named action. In (b), \texttt{error-vs-correction} orders the analysis around the error and its later repair, and a short follow-up query identifies the responsible attachment.

\noindent\textbf{Limitations.} \method requires more computation than single-pass inference (108.8\,s vs.\ 33.1\,s per CrossVid question), like other agentic frameworks. The solver relies on textual observations it cannot always verify. Finally, skill evolution requires labeled target task development data.

\section{Conclusion}
\label{sec:conclusion}

We presented \method, which adapts a coding agent to video understanding by adding a single VLM query command, without hand-designed video tools or prescribed reasoning strategies. With the same model backbones, \method matches or exceeds hand-designed agentic frameworks on cross-video reasoning, long-video understanding, and temporal action localization. Evolved skills further improve every benchmark, including benchmarks they were not evolved on. These results suggest that procedures for gathering video evidence need not be designed by hand and can instead be composed by a general-purpose coding agent. Because this command is its only video-specific component, \method stands to directly benefit from future advances in both coding agents and VLMs.

\section*{LLM Usage Statement}
We used OpenAI Codex and GitHub Copilot to assist with literature discovery and drafting and revising text throughout the manuscript. They also assisted with code for plots, figures, and qualitative visualizations. The authors directed this assistance and retain responsibility for the final manuscript.

{\small
\bibliographystyle{ieeenat_fullname}
\bibliography{main}
}

\clearpage
\setcounter{section}{0}
\renewcommand{\thesection}{\Alph{section}}
\renewcommand{\theHsection}{supp.\arabic{section}}
\setcounter{table}{0}
\renewcommand{\thetable}{S\arabic{table}}
\renewcommand{\theHtable}{supp.\arabic{table}}
\setcounter{figure}{0}
\renewcommand{\thefigure}{S\arabic{figure}}
\renewcommand{\theHfigure}{supp.\arabic{figure}}

\makeatletter
\let\@afterindentfalse\@afterindenttrue
\makeatother
\maketitlesupplementary

\section*{Supplementary overview}

\begin{list}{}{\setlength{\leftmargin}{\parindent}\setlength{\rightmargin}{0pt}\setlength{\itemsep}{0pt}\setlength{\parsep}{0pt}}
\item[] Section~\ref{sec:supp-data-splits}: Dataset partitions
\item[] Section~\ref{sec:imp_details}: Solver and perception interface
\item[] Section~\ref{sec:supp-proposer}: Proposer
\item[] Section~\ref{sec:supp-results}: Additional results
\end{list}

\section{Dataset partitions}
\label{sec:supp-data-splits}

\Cref{tab:supp-data-splits} lists the training, validation, and evaluation partitions used in the reported experiments. Training questions provide examples and execution traces for skill evolution; validation questions are used to select the retained library; evaluation questions measure its performance after selection. CrossVid and MLVU use a 20\% development / 80\% evaluation split, with development questions further divided into training and validation. A fixed random seed of 42 makes the assignment of questions reproducible. MLVU includes all seven multiple-choice and two generation tasks. For PerceptionTest action localization, each record is one video's localization task. Its training and validation partitions are drawn from the official training set, while evaluation uses the official labeled validation set.

CVBench and LongVideoBench are transfer targets only: their questions are not used to evolve or select a library. All CVBench evaluations cover its full set of 1,000 questions; the skill-transfer configuration uses the CrossVid-evolved library. LongVideoBench uses the \emph{long} subset of its official validation set (\cref{tab:main}), containing 564 questions across 188 unique videos, with the MLVU-evolved library and no target-benchmark evolution or selection.

\begin{table}[h]
\centering
\small
\caption{\textbf{Dataset partitions and transfer targets.} Counts are number of questions. Training and validation support skill evolution and library selection; evaluation measures the selected library's performance. Every CVBench evaluation uses all 1,000 questions. Dashes denote no target-benchmark skill evolution.}
\label{tab:supp-data-splits}
\begin{tabular}{@{}l r r r@{}}
\toprule
Benchmark & Train & Validation & Evaluation \\
\midrule
CrossVid & 1,282 & 500 & 7,132 \\
MLVU & 260 & 260 & 2,072 \\
PerceptionTest & 1,635 & 500 & 5,768 \\
\midrule
CVBench (transfer) & -- & -- & 1,000 \\
LongVideoBench (transfer) & -- & -- & 564 \\
\bottomrule
\end{tabular}
\end{table}

\section{Solver and perception interface}
\label{sec:imp_details}

Each question is answered in a fresh coding-agent session with access to the supplied media and a copy of the selected skill library. The solver can read and write files, execute code, and inspect intermediate results. When supported by its underlying model, it can also inspect images directly. The added VLM provides a common interface for requesting observations of images, complete videos, or temporal windows. \Cref{tab:supp-solver-tools} lists the seven general-purpose tools exposed through Pi. The solver invokes \texttt{cva perceive} through \texttt{bash}, loads skill instructions with \texttt{read}, and can execute supporting scripts through \texttt{bash}.

\begin{table}[t]
\centering
\small
\caption{\textbf{Solver tools.} General-purpose tools exposed through the Pi harness.}
\label{tab:supp-solver-tools}
\begin{tabular}{@{}p{0.16\linewidth}p{0.78\linewidth}@{}}
\toprule
Tool & Function \\
\midrule
\texttt{read} & Read files, load skill instructions, and inspect images when supported by the solver backbone. \\
\texttt{write} & Create or overwrite files, including scripts and intermediate results. \\
\texttt{edit} & Make targeted changes to existing files. \\
\texttt{bash} & Execute shell commands and programs, including media processing and \texttt{cva perceive}. \\
\texttt{grep} & Search file contents. \\
\texttt{find} & Find files by name or path pattern. \\
\texttt{ls} & List directory contents. \\
\bottomrule
\end{tabular}
\end{table}

\Cref{fig:supp-solver} shows the solver's task prompt for the configuration with added perception. The prompt supplies the question, answer choices when present, media paths, and any task-provided context. This context can include clip labels, object bounding boxes, or video durations. It does not supply reference answers. The final answer is enclosed in \texttt{<answer>} tags and follows the format requested by the question. For example, action localization requires labeled intervals and confidence scores. Shared input preparation preserves the clips and labels supplied by each benchmark, including tasks in which source chronology is withheld. Proposer prompts are shown in \cref{sec:supp-proposer}.

The perception interface labels inputs \texttt{M0}, \texttt{M1}, and so on in their supplied order, allowing a query to refer to individual sources. Calls are synchronous and return the VLM's textual response. Temporal windows and sampling rates control which video content is inspected; resolution controls visual detail. The initial library contains only the perception skill in \cref{fig:supp-initial-skill}. Its examples document the interface rather than prescribe a question-answering procedure.

\subsection{VLM query statistics}
\Cref{tab:supp-query-stats} summarizes how the solver queries the VLM on the CrossVid test split, with and without evolved skills. With evolved skills, the solver issues slightly fewer queries and more often specifies a temporal window or frame rate explicitly. Frame-rate medians cover only queries that specify a rate; the remaining queries use the interface default.

\begin{table}[h]
\centering
\small
\caption{\textbf{VLM query statistics on CrossVid.}}
\label{tab:supp-query-stats}
\begin{tabular}{@{}p{0.57\linewidth}cc@{}}
\toprule
 & \shortstack{Initial\\library} & \shortstack{Evolved\\library} \\
\midrule
VLM queries per question & 5.2 & 4.9 \\
Queries with a temporal window (\%) & 29.1 & 32.8 \\
\quad Median window length (s) & 23 & 24 \\
Queries specifying a frame rate (\%) & 38.8 & 57.8 \\
\quad Median specified frame rate (fps) & 2.0 & 3.0 \\
Multi-video queries (\%) & 1.9 & 1.3 \\
\bottomrule
\end{tabular}
\end{table}

\subsection{Solver behavior}
\label{sec:supp-media-processing}

\begin{figure*}[!t]
\centering
\pdfbookmark[1]{MOC:243: solver-authored visual grounding}{supp-moc243-execution}
\includegraphics[width=0.79\linewidth]{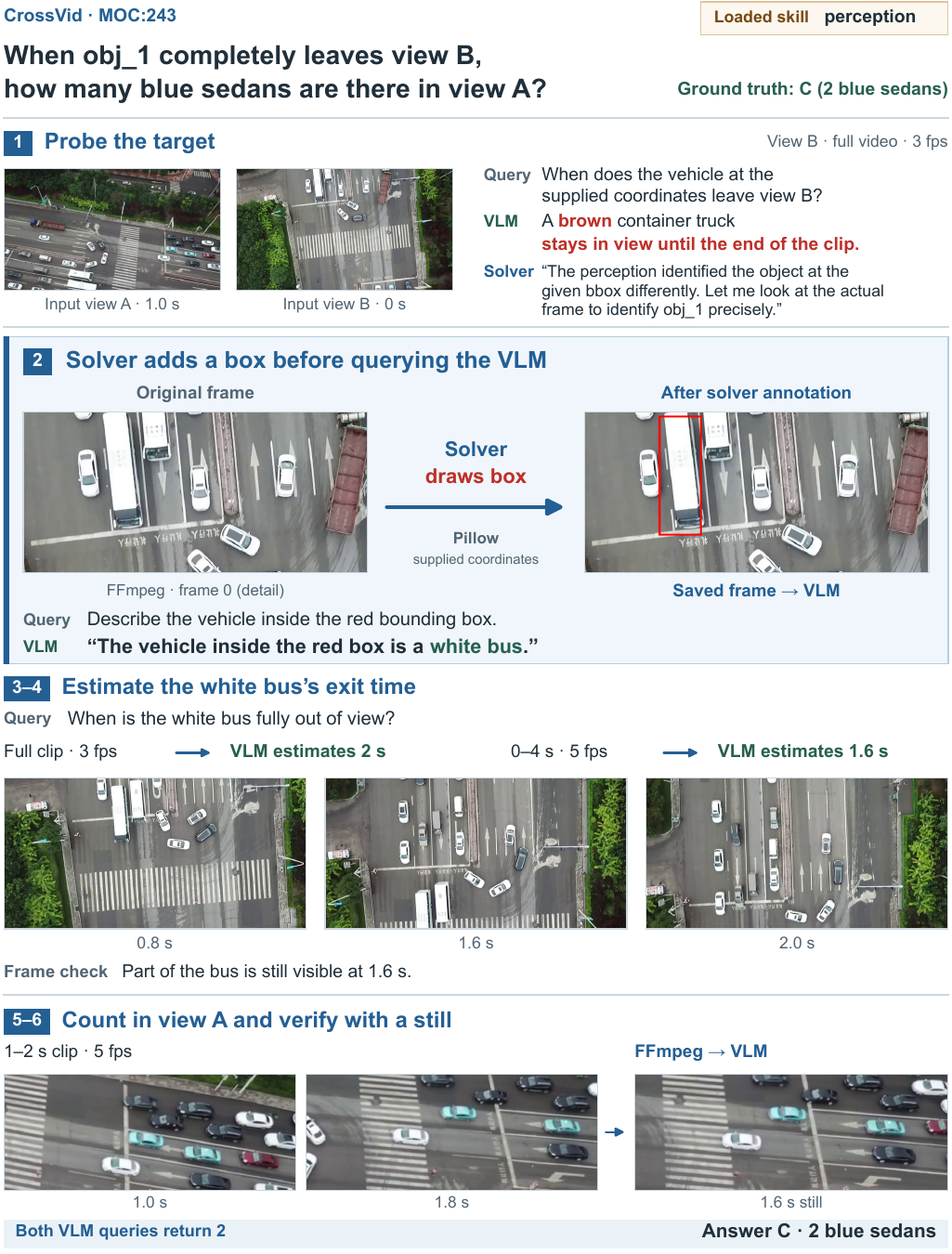}
\caption{\textbf{Solver-authored visual grounding on CrossVid MOC:243.} The solver uses the VLM through the perception interface and loads the initial \texttt{perception} skill. \textbf{(1)} A query on view~B at 3\,fps misidentifies the target as a brown container truck. The solver explicitly flags the mismatch and decides to inspect the actual frame. \textbf{(2)} It extracts frame~0 with FFmpeg, draws the benchmark-provided target box in red using Python/Pillow, and sends the saved image to the VLM through the same interface. The VLM identifies the boxed vehicle as a white bus. \textbf{(3--4)} Queries on the full video at 3\,fps and on 0--4\,s at 5\,fps estimate its exit at 2\,s and then 1.6\,s. \textbf{(5--6)} The solver queries view~A over 1--2\,s at 5\,fps, then verifies the count using a separately extracted 1.6\,s still. Both calls report two blue sedans, yielding the correct answer~C. The example shows a solver-generated visual cue being reused as VLM input. Text is condensed from the recorded execution; displayed frames are reconstructed from the source videos and cropped for readability.}
\label{fig:supp-moc243}
\end{figure*}

The solver can use its existing shell and file tools to extract frames, construct image grids, or perform numerical analysis, then inspect the resulting evidence through the same perception interface. To distinguish these operations from merely invoking a VLM, we count a question as using custom processing when its transcript confirms successful media transformation or numerical image/video analysis. \Cref{fig:supp-moc243} illustrates how the solver combines its general-purpose tools with the perception interface. After an incorrect VLM identification, it uses its shell tool to run FFmpeg and Python/Pillow, extracting a frame and drawing the supplied target box. It then passes the annotated image to the VLM, whose corrected identification guides subsequent temporal queries and cross-view counting. The solver thus constructs visual inputs with its coding tools and uses perception responses to determine its next actions.

\Cref{tab:supp-media-processing} reports a transcript audit of all 5,768 PerceptionTest test questions. The breakdown separates metadata inspection, media transformations, Python usage, and direct image inspection. Categories can overlap. Substantive Python means Python that transforms media or performs numerical image/video analysis, rather than metadata inspection or a tool-availability probe. Metadata inspection occurs frequently, allowing the solver to gather information for how to effectively query the VLM or run processing itself. The solver often makes use of its abilities to supplement visual VLM capabilities through custom media processing and direct image inspection.

\begin{table}[!h]
\centering
\small
\caption{\textbf{Solver behavior breakdown.} Non-VLM perception-related activity exhibited by the solver is summarized. Counts cover all 5,768 PerceptionTest questions; percentages are in parentheses. Categories overlap and are not additive. Direct image reads are solver inspection, distinct from calls to the external VLM.}
\label{tab:supp-media-processing}
\begin{tabular}{@{}l r@{}}
\toprule
Behavior & Activity Count \\
\midrule
Metadata inspection & 4,111 (71.3) \\
Custom media processing & 1,674 (29.0) \\
Substantive Python & 1,265 (21.9) \\
Code file written & 81 (1.4) \\
Direct image read & 50 (0.9) \\
\bottomrule
\end{tabular}
\end{table}

\subsection{Skill loading during evaluation}
\label{sec:supp-skill-loading}

To examine which stored instructions the solver consults, we analyze the evolved-library execution records for CrossVid and MLVU. A skill is counted once per question when the \texttt{read} tool successfully loads the skill instructions. \Cref{tab:supp-skill-loading} gives representative task--skill frequencies, with the observed count and eligible-trace denominator shown separately. CrossVid loading tends to be task-specific: temporal localization instructions are read for all eligible Functional Step Alignment questions, dependency-ordering instructions for all Procedural Step Sequencing questions, and error-versus-correction instructions for 99.2\% of eligible Procedural Error Analysis questions. The solver does not have metadata such as the task of the current question it solves, yet it still correctly loads relevant skills for each task. On MLVU, whole-video coverage is read for all eligible action-counting and summarization questions, but only 14.8\% of needle-retrieval questions. The brief-target-search skill shows the opposite, appearing in 45.6\% of needle-retrieval questions and none of the summarization questions.

\begin{table*}[!t]
\centering
\small
\caption{\textbf{Task-specific skill loading.} Representative rows from the evolved-library audits. Counts refer to successful instruction reads among eligible complete traces for the task, not all evaluation questions. Each skill is counted at most once per question; several skills may be loaded for one question.}
\label{tab:supp-skill-loading}
\begin{tabular}{@{}l p{0.25\textwidth} p{0.36\textwidth} r r@{}}
\toprule
Benchmark & Task & Skill & Read / eligible & Rate (\%) \\
\midrule
CrossVid & Functional Step Alignment & \texttt{temporal-step-localization} & 1,799 / 1,799 & 100.0 \\
 & Procedural Step Sequencing & \texttt{order-steps-by-dependency} & 450 / 450 & 100.0 \\
 & Procedural Error Analysis & \texttt{error-vs-correction} & 630 / 635 & 99.2 \\
 & Behavioral Understanding & \texttt{multi-video-criterion-tally} & 619 / 678 & 91.3 \\
 & Multi-view Object Counting & \texttt{anchor-and-reconcile} & 392 / 417 & 94.0 \\
\midrule
MLVU & Action Counting & \texttt{whole-video-coverage} & 162 / 162 & 100.0 \\
 & Action Order & \texttt{whole-video-coverage} & 204 / 205 & 99.5 \\
 & Video Summarization & \texttt{whole-video-coverage} & 173 / 173 & 100.0 \\
 & Video Summarization & \texttt{brief-target-search} & 0 / 173 & 0.0 \\
 & Needle-in-a-Haystack Retrieval & \texttt{whole-video-coverage} & 42 / 283 & 14.8 \\
 & Needle-in-a-Haystack Retrieval & \texttt{brief-target-search} & 129 / 283 & 45.6 \\
\bottomrule
\end{tabular}
\end{table*}

\section{Proposer}
\label{sec:supp-proposer}

The proposer receives a summary of the current training batch and can inspect the associated questions, reference answers, predictions, and complete execution traces, including perception responses and skill usage. The summary separates incorrect answers, missing answers, and successful executions, and reports which skills were read. This lets the proposer compare the behavior it aims to change with behavior that already succeeds. Prior library snapshots, proposal histories, accuracy summaries, and a persistent notebook support investigation across generations. Validation feedback is restricted to aggregate accuracy summaries. The proposer cannot access validation questions, media, reference answers, predictions, or execution traces. Detailed failure analysis therefore uses training examples, while validation summaries inform library selection and subsequent revisions.

\Cref{fig:supp-brief-batch,fig:supp-brief-validation,fig:supp-brief-diagnosis} show the generic training-brief template. This template shows aggregate validation feedback and the champion-selection branch. The runtime request in \cref{fig:supp-proposer} asks the proposer to diagnose failures before editing the library. \Cref{fig:supp-proposer-initial} gives the first-generation variant without prior history or notebook entries. The complete agenda in \cref{fig:supp-agenda,fig:supp-agenda-rules,fig:supp-agenda-history} specifies the intended update: identify a recurring mechanism, propose a coherent change, and predict how subsequent solver behavior should differ. Skills should respond to observable demands in the question or media, without relying on benchmark identities or particular answers. The proposer records the hypothesis and expected behavior alongside its revisions, so later executions can inform further proposals.

Validation selection is performed separately from the proposal. The validation-gated protocol described in \cref{sec:evolution} evaluates validation performance every generation. A configurable patience window permits further revisions before restoring the best retained library. The proposer receives accuracy summaries but cannot inspect validation examples or traces. The selected library is fixed during test evaluation, and the proposer is not used at test time.

\noindent\textbf{Evolution settings.} By default, we use 10 generations, batches of 64 training questions reused for two consecutive generations, validation after every generation on at most 500 questions, and val-gate patience 2. Libraries are evolved separately for CrossVid, MLVU, and PerceptionTest; CVBench and LongVideoBench use transferred libraries. The solver and proposer use Opus 4.8, with Gemini 3.6 Flash as the VLM in the default configuration.

\section{Additional results}
\label{sec:supp-results}

\subsection{Results across model generations}

\Cref{tab:release-progress} gives the numerical results underlying \cref{fig:release-progress}, together with corresponding MLVU results. Each comparison reuses one skill library across all three solver--VLM pairings, rather than evolving a new library for each generation.

\begin{table*}[t]
\centering
\small
\setlength{\tabcolsep}{6pt}
\renewcommand{\arraystretch}{1.03}
\caption{\textbf{Benefits across model generations.} Within each method group, rows follow the approximately November 2025, July 2026, and September 2026 model pairings. The CrossVid entries give the numerical values plotted in \cref{fig:release-progress}, MLVU results extend that CrossVid-only figure. \gtext{Gray}: base solver without evolved skills. Blue shading: evolved skills. \textbf{Bold}: best within corresponding model generation.}
\label{tab:release-progress}
\begin{tabular}{@{}l l l c cc@{}}
\toprule[1.2pt]
\multirow{2}{*}{\textbf{Method}} & \multirow{2}{*}{\textbf{Solver}} & \multirow{2}{*}{\textbf{VLM}} & \textbf{CrossVid} & \multicolumn{2}{c}{\textbf{MLVU}} \\
\cmidrule(lr){4-4}\cmidrule(lr){5-6}
 & & & \footnotesize Acc.\ \% & \footnotesize M-Avg \% & \footnotesize G-Avg \\
\midrule
Single-pass VLM & -- & Gemini 3 Flash & 47.6 & 76.5 & 5.37 \\
 & -- & Gemini 3.6 Flash & 54.3 & 82.5 & 5.72 \\
 & -- & Gemini 3.8 Flash & 57.7 & 88.0 & 6.78 \\
\midrule
\gtext{\method w/o evolved skills} & \gtext{Opus 4.5} & \gtext{Gemini 3 Flash} & \gtext{60.0} & \gtext{83.6} & \gtext{7.09} \\
 & \gtext{Opus 4.8} & \gtext{Gemini 3.6 Flash} & \gtext{63.3} & \gtext{87.3} & \gtext{8.59} \\
 & \gtext{Opus 5.5} & \gtext{Gemini 3.8 Flash} & \gtext{67.3} & \gtext{91.1} & \gtext{8.90} \\
\midrule
\rowcolor{cvprblue!8}
\method (ours) & Opus 4.5 & Gemini 3 Flash & \textbf{61.8} & \textbf{84.6} & \textbf{7.89} \\
\rowcolor{cvprblue!8}
 & Opus 4.8 & Gemini 3.6 Flash & \textbf{65.6} & \textbf{89.3} & \textbf{9.07} \\
\rowcolor{cvprblue!8}
 & Opus 5.5 & Gemini 3.8 Flash & \textbf{69.4} & \textbf{92.5} & \textbf{9.11} \\
\bottomrule[1.2pt]
\end{tabular}
\end{table*}

\subsection{Gemini solver and configuration transfer}
\label{sec:supp-gemini}

\Cref{tab:gemini-perception} evaluates Gemini 3.6 Flash as the solver, including native-vision inference, added VLM perception through the common interface, and skill evolution with the Gemini configuration. Adding the VLM improves all scores relative to the native-vision coding agent, and evolved skills provide further improvements. With matched Gemini backbones, the base solver also exceeds VideoARM and LensWalk.

\begin{table}[t]
\centering
\small
\setlength{\tabcolsep}{2.4pt}
\renewcommand{\arraystretch}{1.03}
\caption{\textbf{Gemini solver comparison.} All solver and VLM backbones are Gemini 3.6 Flash. Single-pass inference uses the VLM directly; the native-vision coding agent has no separate VLM. MLVU G-Avg is on a 0--10 scale. \textbf{Bold}: best reported score.}
\label{tab:gemini-perception}
\begin{tabular}{@{}l c cc c@{}}
\toprule[1.2pt]
\multirow{2}{*}{\textbf{Method}} & \textbf{CrossVid} & \multicolumn{2}{c}{\textbf{MLVU}} & \textbf{PerceptionTest} \\
\cmidrule(lr){2-2}\cmidrule(lr){3-4}\cmidrule(lr){5-5}
 & \footnotesize Acc.\ \% & \footnotesize M-Avg \% & \footnotesize G-Avg & \footnotesize Action mAP \\
\midrule
Single-pass VLM & 54.3 & 82.5 & 5.72 & 15.0 \\
VideoARM~\cite{yin2026videoarm} & 61.5 & -- & -- & 19.8 \\
LensWalk~\cite{li2026lenswalk} & 64.1 & -- & -- & 21.2 \\
\midrule
Base coding agent & 63.8 & 86.4 & 7.41 & 19.4 \\
\rowcolor{cvprblue!8}
\quad \gtext{+ VLM} & \gtext{67.5} & \gtext{87.9} & \gtext{7.49} & \gtext{23.4} \\
\rowcolor{cvprblue!8}
\quad + evolved skills & \textbf{68.5} & \textbf{89.4} & \textbf{8.43} & \textbf{27.0} \\
\bottomrule[1.2pt]
\end{tabular}
\end{table}

\Cref{tab:supp-configuration-transfer} separately tests whether the libraries evolved with an Opus solver and Gemini VLM remain useful when the solver is changed to Gemini. These are the same libraries from the Opus + Gemini runs, applied to the corresponding benchmarks with the Gemini + Gemini configuration. They improve all four scores over the initial perception-only library and are close to those of Gemini-specific evolution. This demonstrates skill transfer between the tested solver configurations.

\begin{table}[t]
\centering
\small
\setlength{\tabcolsep}{1pt}
\renewcommand{\arraystretch}{1.03}
\caption{\textbf{Skill transfer between solver configurations.} Evaluation uses Gemini 3.6 Flash in both roles for every row. Transferred skills are evolved with Opus 4.8 + Gemini 3.6 Flash. MLVU G-Avg is on a 0--10 scale. \textbf{Bold}: best within each column.}
\label{tab:supp-configuration-transfer}
\begin{tabular}{@{}l c cc c@{}}
\toprule[1.2pt]
\multirow{2}{*}{\textbf{Skill library}} & \textbf{CrossVid} & \multicolumn{2}{c}{\textbf{MLVU}} & \textbf{PerceptionTest} \\
\cmidrule(lr){2-2}\cmidrule(lr){3-4}\cmidrule(lr){5-5}
 & \footnotesize Acc.\ \% & \footnotesize M-Avg \% & \footnotesize G-Avg & \footnotesize Action mAP \\
\midrule
\gtext{w/o evolved skills} & \gtext{67.5} & \gtext{87.9} & \gtext{7.49} & \gtext{23.4} \\
Evolved on Gemini & 68.5 & 89.4 & \textbf{8.43} & \textbf{27.0} \\
Transferred from Opus & \textbf{68.6} & \textbf{89.5} & 7.90 & 26.9 \\
\bottomrule[1.2pt]
\end{tabular}
\end{table}

\subsection{Open-source model results}
\label{sec:supp-open-source}

\Cref{tab:supp-open-source} evaluates Qwen 3.6-27B as both solver and VLM. Relative to single-pass inference, the solver with added perception improves CrossVid accuracy from 44.1\% to 50.4\%, MLVU M-Avg from 72.7\% to 78.3\%, MLVU G-Avg from 5.17 to 5.71, and PerceptionTest action-localization mAP from 14.2 to 17.4. Skill evolution further improves all four scores, reaching 54.4\%, 80.2\%, 6.12, and 20.6, respectively. These results demonstrate that the framework's benefits extend to the tested open-source configuration, rather than depending exclusively on proprietary solver and VLM backbones.

\begin{table*}[t]
\centering
\small
\setlength{\tabcolsep}{6pt}
\renewcommand{\arraystretch}{1.03}
\caption{\textbf{Open-source model results.} All backbones are Qwen 3.6-27B. Single-pass inference uses the VLM directly; the agentic configurations use Qwen in both solver and VLM roles. MLVU G-Avg is on a 0--10 scale. \gtext{Gray}: solver with the initial perception skill. \textbf{Bold}: best score.}
\label{tab:supp-open-source}
\begin{tabular}{@{}l c cc c@{}}
\toprule[1.2pt]
\multirow{2}{*}{\textbf{Method}} & \textbf{CrossVid} & \multicolumn{2}{c}{\textbf{MLVU}} & \textbf{PerceptionTest} \\
\cmidrule(lr){2-2}\cmidrule(lr){3-4}\cmidrule(lr){5-5}
 & \footnotesize Acc.\ \% & \footnotesize M-Avg \% & \footnotesize G-Avg & \footnotesize Action mAP \\
\midrule
Single-pass VLM & 44.1 & 72.7 & 5.17 & 14.2 \\
\rowcolor{cvprblue!8}
\gtext{Solver + perception} & \gtext{50.4} & \gtext{78.3} & \gtext{5.71} & \gtext{17.4} \\
\rowcolor{cvprblue!8}
\quad + evolved skills & \textbf{54.4} & \textbf{80.2} & \textbf{6.12} & \textbf{20.6} \\
\bottomrule[1.2pt]
\end{tabular}
\end{table*}

\subsection{Limitations - weak solver}
\label{sec:supp-small-solver}

Access to tools and a VLM does not by itself ensure better video understanding. \Cref{tab:supp-small-solver} compares single-pass Qwen 3.5-9B with a coding-agent solver using the same model as both solver and VLM. Added perception improves CrossVid accuracy from 26.6\% to 34.3\%, but reduces both MLVU scores and PerceptionTest action-localization mAP. The agentic configuration also incurs substantial timeout rates: 27.7\% on CrossVid, 7.3\% on MLVU, and 41.9\% on PerceptionTest, compared with no timeouts in the single-pass runs. These results suggest that the framework depends on the solver's ability to use tools appropriately and interpret their outputs.

\begin{table*}[t]
\centering
\small
\setlength{\tabcolsep}{6pt}
\renewcommand{\arraystretch}{1.03}
\caption{\textbf{Smaller-model performance and timeouts.} Single-pass inference uses Qwen 3.5-9B directly; solver + perception uses Qwen 3.5-9B in both roles. Timeout rates are percentages of evaluation questions. MLVU G-Avg is on a 0--10 scale; M-Avg, CrossVid accuracy, and action mAP are on a 0--100 scale. \textbf{Bold}: better task score within each column.}
\label{tab:supp-small-solver}
\begin{tabular}{@{}l cc ccc cc@{}}
\toprule[1.2pt]
\multirow{2}{*}{\textbf{Configuration}} & \multicolumn{2}{c}{\textbf{CrossVid}} & \multicolumn{3}{c}{\textbf{MLVU}} & \multicolumn{2}{c}{\textbf{PerceptionTest}} \\
\cmidrule(lr){2-3}\cmidrule(lr){4-6}\cmidrule(lr){7-8}
 & \footnotesize Acc.\ \% & \footnotesize Timeouts \% & \footnotesize M-Avg \% & \footnotesize G-Avg & \footnotesize Timeouts \% & \footnotesize Action mAP & \footnotesize Timeouts \% \\
\midrule
Single-pass VLM & 26.6 & 0 & \textbf{63.1} & \textbf{5.00} & 0 & \textbf{11.8} & 0 \\
Solver + perception & \textbf{34.3} & 27.7 & 61.4 & 4.77 & 7.3 & 4.0 & 41.9 \\
\bottomrule[1.2pt]
\end{tabular}
\end{table*}

On a specific MLVU question \texttt{count:0}, the weak solver makes 57 perception calls. Some intended timestamp scans place timestamps only in the query text, without setting the CLI's temporal-window arguments; they therefore do not restrict the inspected video to those intervals. The solver also uses \texttt{grep "trombone"} to count responses, accepting negative answers that mention ``trombone'' as positive detections. Repeated observation cannot compensate for an incorrect interpretation of the tool interface or its output. In another example, on MLVU \texttt{order:6}, the solver dispatches 92 tool calls without invoking the configured perception CLI. Instead, it attempts nonexistent tools or APIs, tries another provider, and repeatedly analyzes pixel brightness rather than the semantic actions needed to answer the question. These examples illustrate inefficient and inappropriate tool use consistent with a weaker solver backbone.

\subsection{Runtime}

\begin{figure}[t]
\centering
\includegraphics[width=0.85\linewidth]{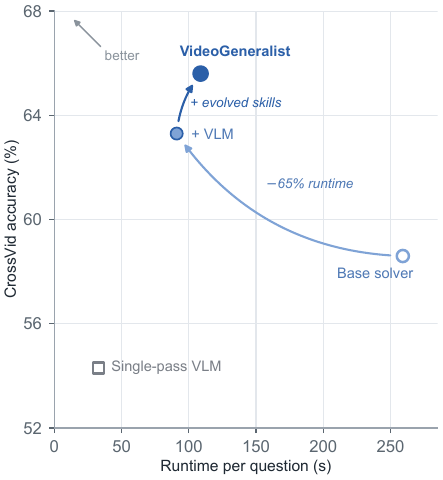}
\caption{\textbf{Accuracy and runtime tradeoff on CrossVid.} Mean wall-clock time per question compared with accuracy. Arrows trace the base solver as we add VLM queries and then evolved skills. Adding VLM queries reduces runtime by 65\% while improving accuracy. \method achieves the best accuracy with a slight increase in runtime.}
\label{fig:runtime}
\end{figure}

\begin{figure*}[!t]
\centering
\pdfbookmark[0]{Recorded execution examples}{supp-executions}
\pdfbookmark[1]{MOC:529: comparing solver configurations}{supp-moc529-execution}
\includegraphics[width=0.975\linewidth]{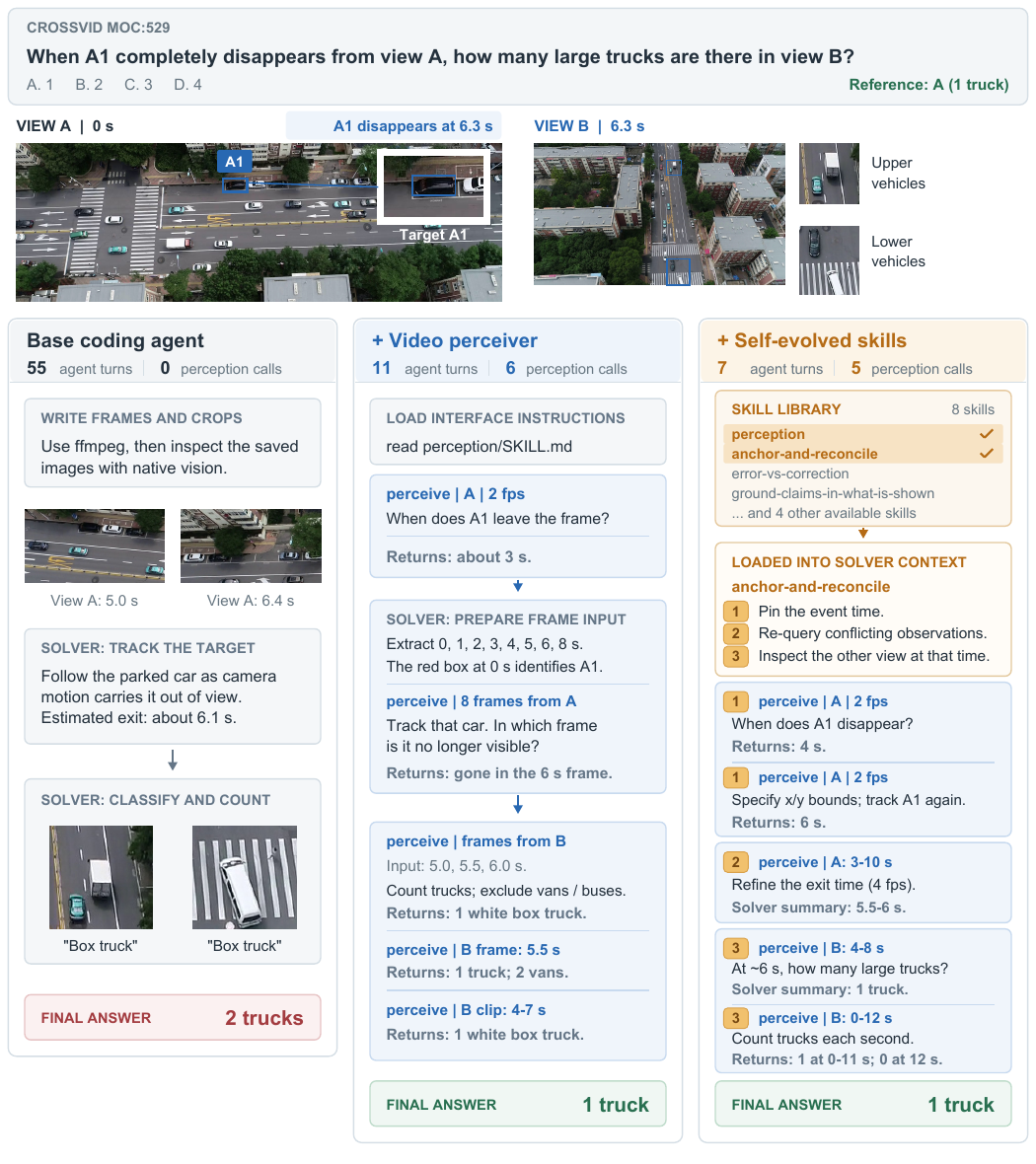}
\caption{\textbf{Recorded execution examples on CrossVid MOC:529.} The base coding agent extracts and inspects frames but classifies two vehicles as trucks. With a VLM, targeted queries distinguish the box truck from vans. The evolved solver additionally selects \texttt{anchor-and-reconcile} from its library and loads its instructions into context. After conflicting event-time estimates, it checks that the reported truck count is unchanged across the plausible interval. Selected calls are condensed; counts cover the full runs. The solver is Opus 4.8, the perceiver VLM is Gemini 3.6 Flash.}
\label{fig:supp-crossvid-traces}
\end{figure*}

\begin{table}[t]
\centering
\small
\setlength{\tabcolsep}{2.5pt}
\renewcommand{\arraystretch}{1.15}
\caption{\textbf{Accuracy and runtime on CrossVid.} Runtime is the mean wall-clock time per question, with all methods run under the same API setup and concurrency. All agentic methods use Opus 4.8 as the reasoning model and Gemini 3.6 Flash as the VLM.}
\label{tab:runtime}
\begin{tabular}{l cc}
\toprule[1.2pt]
\textbf{Method} & \textbf{Acc.\ (\%)} & \textbf{Runtime (s)} \\
\midrule
Single-pass VLM & 54.3 & 33.1 \\
VideoARM~\cite{yin2026videoarm} & 59.0 & 110.6 \\
LensWalk~\cite{li2026lenswalk} & 62.9 & 56.5 \\
\midrule
\rowcolor{cvprblue!8}
\method & \textbf{65.6} & 108.8 \\
\bottomrule[1.2pt]
\end{tabular}
\end{table}

\Cref{fig:runtime} compares accuracy with mean runtime per CrossVid question, with all methods run under the same API setup and concurrency. Without VLM queries, the base solver inspects videos by extracting and viewing frames with its own tools, averaging 259.2\,s per question. Adding the VLM query command reduces this to 91.0\,s, a 65\% reduction, while raising accuracy from 58.6\% to 63.3\%. Evolved skills add 17.8\,s per question with additional context, but further improve accuracy by 2.3 points. \Cref{fig:supp-crossvid-traces} illustrates this progression on one CrossVid question. Without VLM queries, the base solver spends 55 agent turns inspecting extracted frames and counts two trucks. With the perception interface, it answers correctly in 11 turns with 6 VLM queries. With evolved skills, it loads anchor-and-reconcile, finishes in 7 turns with 5 queries, and checks that the count holds across the uncertain disappearance time. While LensWalk is faster (\Cref{tab:runtime}), \method exceeds its accuracy by 2.7 points. At 108.8\,s, \method has a runtime similar to VideoARM's (110.6\,s) and is more accurate.

\subsection{Skills}
\label{sec:supp-skills}

Each skill is a directory containing a \texttt{SKILL.md} file with a name, a short description, and procedural instructions. Optional supporting scripts or templates reside in the same directory. The solver sees skill names and descriptions, then reads a skill's full instructions when relevant; supporting files are invoked as needed. The complete authoring guidance in \cref{fig:supp-authoring,fig:supp-authoring-rules} therefore emphasizes both a clear description of when to use a skill and concrete steps for applying it. This guidance is supplied to the proposer separately from the library delivered to the solver.

The \hyperref[sec:intro]{main paper introduction} referenced a skill which guides the solver to request neutral descriptions rather than leading questions. \Cref{fig:supp-neutral-query-skill} shows the verbatim skill, including an explicit warning about prompting the VLM to find a person taking a picture. This evolved \texttt{multi-video-criterion-tally} skill warns that a leading follow-up can turn an ambiguous gesture into a false-positive observation. It directs the solver to request a neutral, open description and judge whether the described action satisfies the question's criterion. \Cref{fig:supp-evolved-examples} shows two procedures from the evolved CrossVid library: comparing evidence across videos and refining an overview into targeted temporal inspection. 

\noindent\textbf{Presentation of prompts.} The figures reproduce the experimental instructions with line wrapping and punctuation normalized for print. Braced fields are replaced by values at runtime.

\begin{figure*}[p]
\pdfbookmark[0]{Prompt and skill exhibits}{supp-exhibits}
\pdfbookmark[1]{Solver and VLM prompts}{supp-solver-prompts}
\begin{promptpanel}[solverblue]{Solver: per-question task prompt}
\promptfile{solver.txt}
\end{promptpanel}
\begin{promptpanel}[solverblue]{VLM: default system instruction}
\promptfile{perceiver-system.txt}
\end{promptpanel}
\begin{promptpanel}[solverblue]{VLM CLI: examples supplied in the initial skill}
\textbf{One video}
\promptfile{seed-call-1.txt}
\textbf{Multiple media}
\promptfile{seed-call-3.txt}
\textbf{A temporal window with an explicit sampling rate}
\promptfile{seed-call-4.txt}
\end{promptpanel}
\caption{\textbf{Solver and VLM prompts.} The solver task template is reproduced for the configuration with added perception. Braced fields stand for the question, choices, task context, and labeled media paths; optional choices and context are included only when provided. The VLM system instruction is shared across calls by default, while each perception question is written by the solver.}
\label{fig:supp-solver}
\end{figure*}

\begin{figure*}[p]
\pdfbookmark[1]{Initial perception skill}{supp-perception-skill}
\begin{promptpanel}[skillpurple]{Initial solver skill: perception}
\textbf{Name:} \texttt{perception}\\
\textbf{Description:} Perceive image/video content by sending media to a vision model and getting a text answer. Use whenever you need to see what happens in a video to answer a question.

\medskip
\textbf{Perception}

Run \texttt{cva perceive} via Bash to send one or more images or videos to the vision model and get a text answer. Each call is synchronous. Media in one call are labelled \texttt{M0}, \texttt{M1}, and so on in the order supplied.

\medskip
\textbf{Usage}
\promptfile{seed-call-1.txt}
Images use the same interface:
\promptfile{seed-call-2.txt}
Send multiple media in one call:
\promptfile{seed-call-3.txt}
Restrict to a time window (seconds) of a video:
\promptfile{seed-call-4.txt}

\medskip
\textbf{Options}

\smallskip
\begin{tabular}{@{}p{0.20\linewidth}p{0.59\linewidth}p{0.14\linewidth}@{}}
\toprule
Flag & Meaning & Default \\
\midrule
\texttt{--media PATH} & An image or video; repeat to send several & Required \\
\texttt{--prompt TEXT} & The question about the supplied media & Required \\
\texttt{--start S} / \texttt{--end S} & Send only the start--end second window of the video & Whole video \\
\texttt{--fps N} & Requested video sampling rate & Provider default \\
\texttt{--resolution LEVEL} & Per-frame resolution: \texttt{low} / \texttt{medium} / \texttt{high} & \texttt{medium} \\
\texttt{--max-tokens N} & Maximum length of the answer & Uncapped \\
\texttt{--temperature F} & Sampling temperature; \texttt{0.0} = deterministic (same video+prompt $\rightarrow$ same reading); raise toward \texttt{1.0} only to deliberately sample varied readings & \texttt{0.0} \\
\bottomrule
\end{tabular}

\medskip
Do not set a shell timeout around \texttt{cva perceive}; the outer runner already enforces the overall bound.
\end{promptpanel}
\caption{\textbf{Complete initial perception skill.} The Markdown source is typeset with its name, description, instructions, usage examples, and option table. This is the only skill in the initial solver library. It explains how to invoke perception, including joint-media queries and temporal windows, without supplying a video-reasoning strategy.}
\label{fig:supp-initial-skill}
\end{figure*}

\begin{figure*}[p]
\pdfbookmark[1]{Proposer runtime prompts}{supp-proposer-prompts}
\begin{promptpanel}[proposergreen]{Proposer: system instruction appended to the coding-agent runtime}
\promptfile{proposer-system.txt}
\end{promptpanel}
\begin{promptpanel}[proposergreen]{Proposer: per-generation task request}
\promptfile{proposer-request.txt}
\end{promptpanel}
\caption{\textbf{Proposer runtime prompts.} The system addition and complete per-generation task request are reproduced from the Pi proposer. Braced paths identify the agenda, training-batch brief, prior-iteration history, persistent notebook, editable library, and output workspace. This version includes existing history and notebook entries; \cref{fig:supp-proposer-initial} gives the initial variant. The diagnosis and proposal records make the intended effect of an update explicit. The complete agenda and skill-authoring guidance follow.}
\label{fig:supp-proposer}
\end{figure*}

\begin{figure*}[p]
\begin{promptpanel}[proposergreen]{Proposer: first-generation task request}
\promptfile{proposer-request-initial.txt}
\end{promptpanel}
\caption{\textbf{Initial proposer request.} Complete per-generation task template when no history file or previous notebook exists. Later requests add the history clause and change the notebook clause as shown in \cref{fig:supp-proposer}; the agenda and system addition are unchanged.}
\label{fig:supp-proposer-initial}
\end{figure*}

\begin{figure*}[p]
\pdfbookmark[1]{Training BRIEF}{supp-training-brief}
\begin{promptpanel}[proposergreen]{Training BRIEF, part 1: inventory and batch feedback}
\promptfile{proposer-brief-1.txt}
\end{promptpanel}
\caption{\textbf{Generic training-BRIEF template, part 1 of 3.} Rendered from the implementation with symbolic runtime fields. The skill and task entries stand for repeated rows. Counts, scores, and paths are placeholders, not experimental measurements. Per-question perception-latency annotations are omitted because they are conditional data fields.}
\label{fig:supp-brief-batch}
\end{figure*}

\begin{figure*}[p]
\begin{promptpanel}[proposergreen]{Training BRIEF, part 2: aggregate validation and input access}
\promptfile{proposer-brief-2.txt}
\end{promptpanel}
\caption{\textbf{Generic training-BRIEF template, part 2 of 3.} The aggregate-only validation branch and training-input pointers. Runs exposing per-task validation trends replace the aggregate-only closing instruction with a task-level table.}
\label{fig:supp-brief-validation}
\end{figure*}

\begin{figure*}[p]
\begin{promptpanel}[proposergreen]{Training BRIEF, part 3: outcome groups and revision instructions}
\promptfile{proposer-brief-3.txt}
\end{promptpanel}
\caption{\textbf{Generic training-BRIEF template, part 3 of 3.} One symbolic training example stands for each outcome group. The final champion-selection block is conditional.}
\label{fig:supp-brief-diagnosis}
\end{figure*}

\begin{figure*}[p]
\pdfbookmark[1]{Complete proposer agenda}{supp-proposer-agenda}
\begin{promptpanel}[proposergreen]{Complete proposer agenda, part 1: objective and diagnosis}
\promptfile{proposer-agenda-1.txt}
\end{promptpanel}
\caption{\textbf{Complete proposer agenda, part 1 of 3.} The opening, optimization objectives, falsifiable-proposal requirements, and whole-batch diagnosis instructions are reproduced in source order.}
\label{fig:supp-agenda}
\end{figure*}

\begin{figure*}[p]
\begin{promptpanel}[proposergreen]{Complete proposer agenda, part 2: hard rules}
\promptfile{proposer-agenda-2.txt}
\end{promptpanel}
\caption{\textbf{Complete proposer agenda, part 2 of 3.} All hard rules, including generalization, supporting-artifact restrictions, revision moves, and file-access instructions. This segment continues immediately after \cref{fig:supp-agenda}.}
\label{fig:supp-agenda-rules}
\end{figure*}

\begin{figure*}[p]
\begin{promptpanel}[proposergreen]{Complete proposer agenda, part 3: history, notebook, and authoring}
\promptfile{proposer-agenda-3.txt}
\end{promptpanel}
\caption{\textbf{Complete proposer agenda, part 3 of 3.} The remaining history, proposal-record, notebook, and authoring instructions. Together, the three agenda figures reproduce the complete source file.}
\label{fig:supp-agenda-history}
\end{figure*}

\begin{figure*}[p]
\pdfbookmark[1]{Complete skill-authoring guidance}{supp-skill-authoring}
\begin{promptpanel}[skillpurple]{Complete skill-authoring guidance, part 1: role and package format}
\promptfile{skill-authoring-1.txt}
\end{promptpanel}
\caption{\textbf{Complete skill-authoring guidance, part 1 of 2.} Frontmatter, role description, and package format. The named alignment skill is a format example, not another initial solver skill. This authoring guidance is supplied only to the proposer.}
\label{fig:supp-authoring}
\end{figure*}

\begin{figure*}[p]
\begin{promptpanel}[skillpurple]{Complete skill-authoring guidance, part 2: effectiveness and revision}
\promptfile{skill-authoring-2.txt}
\end{promptpanel}
\caption{\textbf{Complete skill-authoring guidance, part 2 of 2.} All effectiveness rules and per-round editing instructions, continuing immediately after \cref{fig:supp-authoring}. The two figures reproduce the complete authoring skill.}
\label{fig:supp-authoring-rules}
\end{figure*}

\begin{figure*}[p]
\pdfbookmark[1]{Evolved skill examples}{supp-evolved-skills}
\begin{promptpanel}[skillpurple]{Evolved skill: neutral follow-up queries}
\textbf{Name:} \texttt{multi-video-criterion-tally}
\medskip
\promptfile{evolved-neutral-queries.txt}
\end{promptpanel}
\caption{\textbf{Guidance against leading perception queries.} Verbatim excerpt, with presentation punctuation normalized, from the skill's second step. It recommends an open description when rechecking a negative observation and warns that asking the VLM to find a particular action can elicit a false positive.}
\label{fig:supp-neutral-query-skill}
\end{figure*}

\begin{figure*}[p]
\begin{promptpanel}[skillpurple]{Evolved skill excerpt: cross-video comparison}
\promptfile{evolved-comparison.txt}
\end{promptpanel}
\begin{promptpanel}[skillpurple]{Evolved skill excerpt: overview followed by temporal inspection}
\promptfile{evolved-temporal.txt}
\end{promptpanel}
\caption{\textbf{Examples of evolved procedural guidance.} Excerpts from evolved skills illustrate cross-source comparison and temporal refinement. The commands, example windows, and warnings are reproduced as stored in the skills.}
\label{fig:supp-evolved-examples}
\end{figure*}

\end{document}